\documentclass[letterpaper]{article} 
\usepackage[preprint]{aaai2027}
\usepackage[hyphens]{url}  
\usepackage{graphicx} 
\usepackage{natbib}  
\usepackage{caption} 
\usepackage{amsmath}
\usepackage{amssymb}
\usepackage{algorithm}
\usepackage{algorithmic}

\usepackage{booktabs}
\usepackage{multicol}

\title{Consensus Is Not Evidence: Rethinking Self-Reward for Test-Time VLM Improvement}
\author{
    Mingsi Liu\textsuperscript{1}, Haipeng Li\textsuperscript{2}, Jingyu Hu\textsuperscript{3}, Jiahao Ge\textsuperscript{3}, Linlong Fan\textsuperscript{4}, Zhengzhe Liu\textsuperscript{1}\corresponding
}
\affiliations{
    \textsuperscript{1}Lingnan University\\
    \textsuperscript{2}The Hong Kong University of Science and Technology\\
    \textsuperscript{3}Department of Computer Science and Engineering, The Chinese University of Hong Kong\\
    \textsuperscript{4}vivo Mobile Communication Co. Ltd\\
    zhengzheliu@ln.edu.hk
}

\newenvironment{datasetprompt}[1]
{\par\noindent\begin{minipage}{\linewidth}%
\setlength{\parskip}{0pt}%
\noindent\textbf{#1}\par\nobreak%
\fontsize{7}{8}\selectfont\ttfamily\raggedright\noindent\ignorespaces}
{\par\end{minipage}\par\smallskip}

\begin{document}

\maketitle

\begin{abstract}
Label-free, model-intrinsic test-time methods often improve
vision--language models (VLMs) by sampling multiple responses and
treating their agreement as evidence of correctness, either for response
selection or model adaptation. Repeated sampling can reduce stochastic
variation, but the reliability of the
resulting consensus still depends on how agreement is measured, how
certain the response distribution is, and whether repeated answers are
grounded in the current visual input rather than a shared response bias.
We therefore ask: \emph{when is such consensus actually reliable?}
Across constrained and open-vocabulary visual question answering benchmarks,
we identify three recurring failures. Exact matching splits semantically
equivalent responses and underestimates support for the same answer.
Consensus becomes less reliable when sampled responses are divided among
more competing answers. Moreover, highly consistent predictions can
remain unchanged after image intervention, showing that repeated
agreement does not necessarily reflect evidence from the image.
These findings reveal a distinct requirement for test-time
self-improvement: semantic agreement, group uncertainty, and visual
dependence must be expressed as label-free candidate-level signals,
rather than statistics that merely describe the response group as a
whole. We therefore introduce PROVE, a simple yet effective unified verifier that measures
semantic support, adjusts reward sharpness according to group
uncertainty, and estimates image dependence through visual intervention. PROVE requires neither external supervision nor an auxiliary model.
The same score supports both test-time scaling (TTS) and
test-time reinforcement learning (TTRL).
Across eleven benchmarks, PROVE outperforms the strongest TTS baseline by
\(4.08/6.69\) points and the strongest TTRL baseline by
\(2.56/12.55\) points on constrained/open-vocabulary tasks, showing that reliable consensus must be
semantic, uncertainty-aware, and visually grounded.
\end{abstract}

\begin{links}
    \link{Code and supplementary material}{https://github.com/mingsiliu557/PROVE}
\end{links}

\section{Introduction}

Test-time computation provides a promising way to improve
vision--language models (VLMs) after deployment without collecting new
task-specific annotations. A model may sample multiple responses and
select among them while keeping its parameters fixed, as in test-time
scaling~\cite{wang2023selfconsistency,test-time-scaling}, or use
signals from these responses as rewards to update its parameters on
unlabeled test inputs, as in test-time reinforcement
learning~\cite{ttrl,singh2025ttrv,zhao2025intuitor}. We focus on
label-free, model-intrinsic variants, which derive verification signals
from the evaluated VLM's own outputs and internal states without
auxiliary models. Although these variants differ in whether the model is
updated, both depend on the same decision: which sampled responses
should be trusted?

Output consensus provides a simple answer. Majority voting selects the
answer that appears most often, while methods such as TTRL and TTRV derive self-supervision from exact-match answer counts to guide policy optimization ~\cite{ttrl,singh2025ttrv}. Repeated
sampling can reduce random variation~\cite{manakul2023selfcheckgpt}, but the sampled responses are not
independent judgments. They are produced by the same model and may share
the same limitations and response tendencies. Specifically, test-time
consensus can fail in three ways. Its measured strength may depend on how
responses are compared; its reliability may depend on the distribution
of the sampled answers; and a shared response tendency may appear
repeatedly without support from the current image input.

These failures affect both test-time settings. In TTS, an unreliable
consensus may cause the wrong candidate to be selected. In test-time
reinforcement learning, the same signal is further used as
self-generated supervision. Consensus therefore tells us what the model
repeatedly predicts, but not whether the favored response is correct or
why it is repeated. This issue is especially important for VLMs, whose
responses may reflect visual evidence, linguistic regularities, answer
priors, and different ways of expressing the same meaning. We therefore
ask:
\begin{quote}
\emph{When does output consensus constitute reliable evidence for
test-time VLM improvement?}
\end{quote}
We study this question across constrained-answer and open-vocabulary VQA
benchmarks and identify three recurring ambiguities in the interpretation
of consensus.

First, consensus depends on how agreement is defined. Exact matching consensus
separates responses that express the same meaning in different forms.
Across three open-vocabulary VQA benchmarks, it assigns
\(23.46\%\)--\(57.26\%\) less support to the correct meaning than
semantic grouping. Thus, surface frequency can misrepresent which
candidate is most strongly supported.
Second, consensus reliability depends on the uncertainty of the full
response distribution. Across six constrained-answer benchmarks,
majority-vote accuracy decreases from \(52.44\%\) in low-entropy groups
to \(37.20\%\) in high-entropy groups. Moreover, adding the same entropy
term to every candidate, as in TTRV, cannot affect their relative
advantages after GRPO~\cite{shao2024deepseekmath} normalization.
Third, repeated agreement does not necessarily imply repeated visual
support. After replacing the image while keeping the question unchanged,
the majority answer remains the same for \(45.48\%\)--\(61.86\%\) of
questions, with higher image invariance in stronger-consensus groups. This
shows that a shared response tendency can recur across rollouts and form
a strong but visually unsupported consensus.

Together, these findings reveal three questions hidden behind consensus:
\emph{which responses express the same meaning, how reliable their
agreement is, and what evidence produces that agreement}. They also
define the requirements of a useful test-time verifier. It should assign
a relative reliability score to each candidate based on semantic
support, group uncertainty, and visual dependence, rather than only
describe the response group as a whole. In the weight-updating setting,
these candidate-level differences must also remain effective after
group-relative reward normalization.

Based on these observations, we introduce \emph{Proxy Reward from Output
Consensus and Visual Evidence} (PROVE), a unified label-free verifier for
test-time VLM improvement. PROVE measures candidate support in semantic
representation space, uses group uncertainty to control how decisively
this support is interpreted, and estimates visual dependence from the
likelihood change caused by suppressing visual attention. The same
candidate-level score is used in both test-time settings: it directly
ranks responses when the model is frozen and provides relative rewards
for group-relative policy optimization when the model is updated.

We evaluate PROVE on eight answer-constrained VLM benchmarks and three
open-vocabulary VQA benchmarks. Under training-free selection, PROVE
outperforms the strongest TTS baseline by \(4.08\) and \(6.69\) percentage
points on constrained-answer and open-vocabulary benchmarks, respectively.
Under test-time reinforcement learning, it outperforms the strongest baselines by \(2.56\) and \(12.55\) points. The improvements
also transfer from InternVL3-2B to Qwen2.5-VL-7B, suggesting that the
observed limitations and the resulting verifier are not specific to a single model family.

Our contributions are threefold:
\begin{itemize}
    \item We present a systematic study of when output consensus provides reliable supervision for test-time VLM improvement, identifying three ways in which it fails.
    \item Based on these findings, we formulate test-time verification as  reliability estimation and introduce PROVE, a simple yet unified
    label-free verifier that combines semantic support, uncertainty
    calibration, and visual dependence. The same verifier applies to both
    training-free selection and test-time reinforcement learning.
    \item We evaluate PROVE across eleven benchmarks and multiple VLM
    backbones, consistently outperforming strong TTS and TTRL baselines.
\end{itemize}
\section{Related Work}

\subsection{Test-Time Self-Improvement}
Test-time scaling (TTS) improves individual predictions by allocating additional inference-time computation to sampling, search, and candidate selection~\cite{test-time-scaling}. Self-consistency selects by majority vote, using agreement as a proxy for correctness~\cite{wang2023selfconsistency}. Self-Certainty instead ranks candidates by the model's predictive confidence~\cite{kang2025selfcertainty}. A single verifier can in principle serve both selection and reinforcement learning, as shown by CRM~\cite{zhang2026crm}; unlike its separately trained process reward model, ours is derived entirely from the model's own outputs. In TTS, the verifier selects a candidate without updating the model.

Test-time reinforcement learning (TTRL) instead converts test-time feedback into rewards for policy optimization. TTRL uses majority-vote pseudo-labels \cite{ttrl}; TTRV extends this paradigm to VLMs with answer-frequency and group-entropy rewards \cite{singh2025ttrv}; and Intuitor uses self-certainty \cite{zhao2025intuitor}. Despite their different formulations, these rewards estimate candidate quality primarily from the model's output distribution, leaving verifier reliability unresolved.

\subsection{Verification Signals for VLMs}
Here, we use a verifier to mean a candidate-level scoring rule whose output serves as a proxy for correctness or reliability, either for response selection or reward construction. In label-free settings, exact-match frequency provides the simplest such signal: a response is supported by how often the same answer string appears among sampled outputs. This is natural when answers follow a constrained form, but fragments support among semantically equivalent surface forms in open-vocabulary VQA. Semantic voting and representation-space agreement relax string identity by measuring similarity among response representations \cite{jiang2025semanticvoting,ontalvilla2026agreement}, typically via a separate encoder; in contrast, our density reward is computed from the policy's own representations, requiring no external model. Semantic Entropy measures uncertainty over meaning-equivalent classes~\cite{farquhar2024semanticentropy}, while confidence-based methods estimate self-certainty from the model's predictive distribution \cite{kadavath2022know,kang2025selfcertainty,li2024stta}. Unlike these, which quantify uncertainty or select a single answer, we use representation-space density to assign a continuous candidate-level reward. These approaches provide richer measures of semantic support and uncertainty, but remain principally derived from the model's outputs~\cite{chen2023usc}.

For VLMs, an informative output-space signal does not by itself establish that a response is supported by the image~\cite{li2023pope,guan2024hallusionbench,jing2024faithscore,he2025removedobjects,rudman2026prompt}. VQA models can exploit linguistic regularities and answer priors while underusing visual information \cite{goyal2017making,agrawal2018dont}. Recent methods incorporate visual evidence through training rewards~\cite{li2026visionsr1,xiao2025perceptionr1,liu2025visionreasoner}, inference-time aggregation~\cite{wang2026seeing}, or auxiliary objectives that contrast original and perturbed images~\cite{wang2026papo,yu2026cfpo}. Concurrent to our work, CFPO uses attention-level counterfactuals in RL; unlike its saliency-based suppression and regularizer formulation, we use a uniform intervention as a label-free reward. Existing work therefore largely treats semantic support, uncertainty, and visual dependence as separate signals, leaving underexplored a label-free, candidate-level verifier that integrates them across response selection and single-policy test-time optimization.

\section{Observation}
\label{sec:observation}

\begin{figure}[t]
    \centering
    \includegraphics[width=\columnwidth]{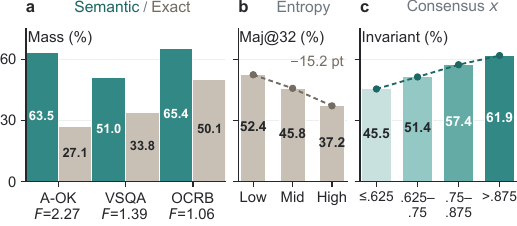}
    \caption{Three ways output consensus fails as a test-time signal.
(a) Exact matching underestimates correct semantic support (reward mass\%) across three
open-vocabulary benchmarks; F is the mean number of surface forms per correct answer.
(b) Majority-vote accuracy falls as response entropy increases.
(c) Image invariance rises with consensus strength x (the majority-answer share
    among 32 rollouts).}
    \label{fig:verifier-analysis}
\end{figure}

Output consensus is appealing as a test-time supervision signal because
it can be obtained without labels or an external verifier. A frequently repeated answer appears more likely to be correct, and can therefore be selected or reinforced.
However, this interpretation rests on several implicit assumptions about what the agreement represents. We investigate three basic questions:
\emph{What should count as the same answer? When is the resulting
consensus reliable? Does that consensus actually depend on the image?}

We randomly sample 250 questions per benchmark and generate 32 responses per question with the unadapted InternVL3-2B~\cite{internvl3}. Figure~\ref{fig:verifier-analysis}(a) uses A-OKVQA, VisualSimpleQA, and OCRBench~\cite{schwenk2022aokvqa,wang2025visualsimpleqa,liu2024ocrbench}; panels (b,c) use MME, AI2D, RealWorldQA, SEED, MathVista, and MathVerse~\cite{mme,ai2d_kembhavi2016diagram,ai2024grok_real,li2023seed_benchmark,mathvista,mathverse}. Ground-truth labels and semantic clusters are used only post hoc.

\paragraph{What does exact matching miss?}
Exact-match frequency assumes that different answer strings represent
different outcomes. This assumption is reasonable for constrained
answer spaces, but underestimates agreement in open-vocabulary generation,
where ``two,'' ``2,'' and ``there are two'' express
the same meaning. Following Semantic Entropy
\cite{farquhar2024semanticentropy}, we cluster responses
by bidirectional entailment to identify meaning-equivalent answers. Qwen2.5-VL-7B-Instruct~\cite{qwen2.5vl} serves as the entailment evaluator.

For each question, we examine the semantic cluster of the correct answer, and let F denote the average number of distinct answer strings it contains. We compare the correct-answer reward mass after pooling equivalent responses, \(R_{\mathrm{sem}}\), with that under exact-string
counting, \(R_{\mathrm{exact}}\). Their relative difference is
\begin{equation}
    D_{\mathrm{frag}}
    =
    1-\frac{R_{\mathrm{exact}}}{R_{\mathrm{sem}}}.
\end{equation}
We report \(D_{\mathrm{frag}}\) only for questions where the correct answer has multiple surface forms (\(F>1\)).
On A-OKVQA, the correct
answer is expressed using \(2.27\) distinct strings per question on
average. Exact matching assigns the correct answer only \(27.15\%\) of the reward, versus \(63.53\%\) under semantic grouping, underestimating its support by \(57.26\%\) (Figure~\ref{fig:verifier-analysis}(a)). The reduction remains
substantial on VisualSimpleQA and OCRBench, reaching \(33.7\%\) and
\(23.46\%\), respectively. Thus, exact matching measures repeated
wording rather than repeated meaning and can substantially underestimate
support for a correct open-vocabulary answer.

\paragraph{Does response uncertainty affect consensus reliability?}
A majority answer reveals which response appears most often, but not how the remaining responses are distributed. We therefore use answer entropy: higher entropy indicates that responses are spread across more competing answers.

After removing groups without valid responses, we divide the remaining
1,421 groups into low-, medium-, and high-entropy bins. As shown in
Figure~\ref{fig:verifier-analysis}(b), majority-vote accuracy decreases
from \(52.44\%\) in the low-entropy bin to \(45.80\%\) in the
medium-entropy bin and \(37.20\%\) in the high-entropy bin. Thus,
majority voting becomes less reliable as responses spread across competing answers.

TTRV also incorporates answer entropy into the reward. However, all candidates from the same question receive the same entropy value. This value disappears when GRPO subtracts the
group-average reward:
\begin{equation}
\left(r_i+\lambda H\right)
-
\frac{1}{N}\sum_{j=1}^{N}\left(r_j+\lambda H\right)
=
r_i-\frac{1}{N}\sum_{j=1}^{N}r_j.
\label{eq: entropy_grpo}
\end{equation}

\paragraph{Does consensus reflect visual evidence?}
Repeated answers may reflect either consistent use of the image or linguistic priors that favor one answer regardless of it. We therefore test whether stronger consensus corresponds to greater image sensitivity.

For each question, we replace the image with an unrelated one while keeping the question fixed and sample 32 responses under each. A prediction is considered \emph{image-invariant} if both inputs yield the same Maj@32 answer. The consensus strength under the original image is
\(x=n_{\mathrm{maj}}/32\), where \(n_{\mathrm{maj}}\) is the majority count.

As shown in Figure~\ref{fig:verifier-analysis}(c), stronger consensus
does not correspond to greater sensitivity to the image. When at most
\(62.5\%\) of the original-image rollouts agree on the majority answer,
\(45.48\%\) of the questions still produce the same majority answer
after image replacement. This fraction increases across the consensus
bins and reaches \(61.86\%\) when more than \(87.5\%\) of the rollouts agree.
Output consensus thus measures repetition but cannot establish whether the image supports the answer.

\paragraph{Discussion.}
The above analyses reveal that ``consensus'' hides three different
questions. First, what counts as agreement depends on whether responses are matched by exact string or by meaning. Second, how reliable that agreement is depends on the uncertainty of the response distribution. Third, whether agreement reflects the image is not guaranteed by consensus alone—strong agreement can persist even when the image is irrelevant. These findings suggest that a reliable test-time
signal for VLMs should characterize consensus in semantic space, account
for group-level uncertainty, and separately measure dependence on visual
evidence.

\section{From Observations to a Unified Verifier}
\label{sec:method}

\begin{figure*}[t]
    \centering
    \includegraphics[width=\textwidth]{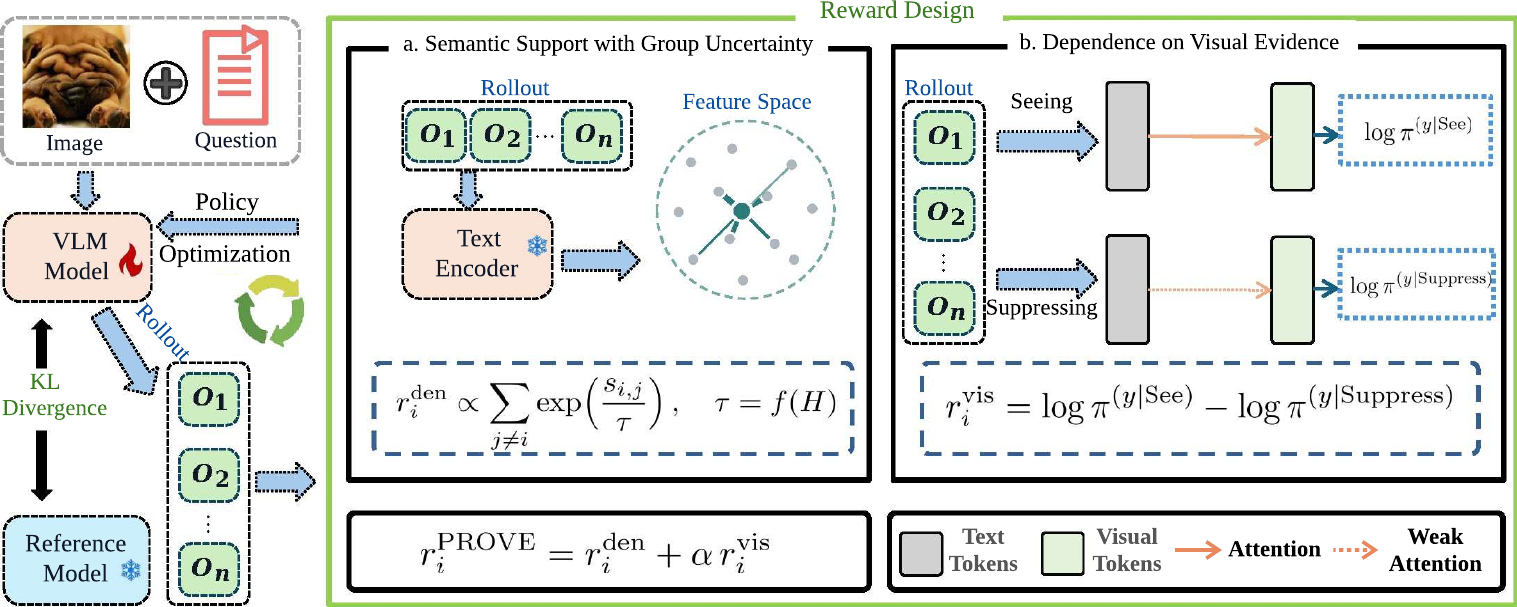}
    \caption{Overview of PROVE. Sampled responses receive an entropy-conditioned semantic-density score and a visual-dependence score; their sum defines a candidate-level verifier reusable for test-time scaling and test-time reinforcement learning.}
    \label{fig:prove-overview}
\end{figure*}

The preceding analysis shows that answer frequency alone provides an
incomplete measure of response reliability. We therefore introduce PROVE, a unified label-free verifier that scores each response by its semantic support, the uncertainty of its response group, and its dependence on the image. The same score serves both test-time scaling and test-time reinforcement learning.
Figure~\ref{fig:prove-overview} summarizes the overall pipeline.

\begin{table*}[t]
\centering
\scriptsize
\setlength{\tabcolsep}{3.2pt}
\resizebox{\textwidth}{!}{%
\begin{tabular}{lccccccccc}
\toprule
Method & MME & AI2D & RealWorldQA & SEED & MathVista & MathVerse & CRPE & CAPTURe & Avg. \\
\midrule
(a) InternVL3-2B & 17.04 & 39.68 & 63.47 & 24.99 & 58.26 & 44.10 & 71.92 & 60.27 & 47.47 \\
\midrule
\multicolumn{10}{l}{\emph{Test-time scaling}} \\
Majority voting & 25.06 & 50.59 & 63.40 & 36.49 & 61.22 & 46.09 & 71.99 & 69.84 & 53.09 \\
Self-Certainty & 53.68 & 69.34 & 55.95 & 66.16 & 55.31 & 41.67 & 70.24 & 70.15 & 60.31 \\
\textbf{PROVE (selection)} & \textbf{55.14} & \textbf{72.97} & \textbf{64.71} & \textbf{67.43} & \textbf{64.73} & \textbf{46.53} & \textbf{72.34} & \textbf{71.25} & \textbf{64.39} \\
\midrule
\multicolumn{10}{l}{\emph{Test-time reinforcement learning}} \\
TTRV (officially reported) & 11.06 & 67.75 & 64.29 & 48.85 & 66.11 & \textbf{48.51} & 72.00 & 78.64 & 57.15 \\
TTRL & 78.43 & 67.52 & 64.84 & 58.37 & 65.08 & 45.75 & 71.25 & 70.14 & 65.17 \\
TTRV (our reproduction) & 75.31 & 71.82 & 63.91 & 66.72 & 64.49 & 46.14 & 72.16 & 77.55 & 67.26 \\
Intuitor & 77.77 & 71.45 & 64.83 & 70.33 & 62.65 & 45.52 & 72.05 & 70.43 & 66.88 \\
\textbf{PROVE} & \textbf{79.89} & \textbf{73.19} & \textbf{66.01} & \textbf{73.54} & \textbf{66.12} & 47.73 & \textbf{73.22} & \textbf{78.86} & \textbf{69.82} \\
\midrule
(b) Qwen2.5-VL-7B-Instruct & 85.41 & 79.40 & 70.45 & 77.37 & 77.14 & 60.32 & 74.67 & 69.23 & 74.25 \\
\midrule
\multicolumn{10}{l}{\emph{Test-time reinforcement learning}} \\
TTRV & 85.55 & 78.23 & 70.72 & 77.33 & 78.16 & 60.74 & 75.48 & 69.54 & 74.47 \\
\textbf{PROVE} & \textbf{86.35} & \textbf{79.81} & \textbf{71.84} & \textbf{78.51} & \textbf{79.38} & \textbf{61.44} & \textbf{76.85} & \textbf{70.14} & \textbf{75.54} \\
\bottomrule
\end{tabular}
}

\caption{Results on eight constrained-answer benchmarks. (a) InternVL3-2B reports the main comparison; (b) Qwen2.5-VL-7B-Instruct evaluates cross-backbone transfer. \emph{Avg.} is average accuracy; best results are shown in bold.}
\label{tab:constrained-results}

\end{table*}

\subsection{Problem Setup}
\label{sec:problem_setup}

Given an image \(I\) and a question \(q\), a VLM generates \(N\)
candidate responses \(\mathcal{G}(I,q)=\{y_1,\ldots,y_N\}\).
Because the correct answer is unavailable at test time, our goal is to
assign each candidate a reliability score using only the input and the
sampled responses, \(R_i=\mathcal{V}\bigl(y_i;\mathcal{G}(I,q),I,q\bigr)\), where \(\mathcal{V}\) denotes the verifier.

For training-free selection, the response with the highest score is
returned. For test-time reinforcement learning, the same scores are
converted into group-relative advantages and used by the standard GRPO
objective. Thus, both settings ask:
\emph{which sampled response should be trusted?}

\subsection{Measuring Agreement in Semantic Space}
\label{sec:semantic-density}

Our first observation shows that exact matching underestimates consensus when the same answer is expressed differently: frequency-based verifiers suit constrained answer spaces but split meaning-equivalent responses in open-vocabulary questions. We therefore measure agreement from response meanings rather than extracted strings.

Specifically, as shown in Figure~\ref{fig:prove-overview}(a), we compute \(f_{\mathrm{text}}(y_i)\) by mean-pooling the final-layer token representations of the normalized final answer \(y_i\) from the VLM's text encoder:
\begin{equation}
e_i
=
\frac{f_{\mathrm{text}}(y_i)}
{\lVert f_{\mathrm{text}}(y_i)\rVert_2},
\qquad
s_{ij}
=
e_i^{\top}e_j,
\end{equation}
where \(s_{ij}\) measures the semantic similarity between two responses.
We define the semantic density of \(y_i\) as
\begin{equation}
d_i
=
\sum_{j\ne i}s_{ij}.
\label{eq:raw-semantic-density}
\end{equation}

A response receives a larger \(d_i\) when many samples express a similar meaning, even with different wording, while an isolated response receives little support. This measure requires neither a fixed answer set nor exact-string recurrence.

\subsection{Calibrating Semantic Support with Group Uncertainty}
\label{sec:entropy-temperature}

Our second observation shows that consensus becomes less reliable as sampled answers disperse. We therefore use group
uncertainty to modulate the semantic-support reward rather than add a separate term.

Let \(\{p_k\}_{k=1}^{K}\) denote the empirical answer distribution within a
rollout group. We quantify its uncertainty using normalized answer entropy:
\begin{equation}
H_{\mathrm{ans}}
=
\begin{cases}
-\dfrac{1}{\log K}
\displaystyle\sum_{k=1}^{K}p_k\log p_k, & K>1,\\[6pt]
0, & K=1.
\end{cases}
\label{eq:answer-entropy}
\end{equation}
Low \(H_{\mathrm{ans}}\) indicates concentration; high \(H_{\mathrm{ans}}\), dispersion.

Since TTRV's additive entropy term cancels under GRPO (Eq.~\ref{eq: entropy_grpo}), we instead use entropy to set the temperature of the semantic-density score (Figure~\ref{fig:prove-overview}(a)).
\begin{equation}
\tau
=
\tau_0+\beta H_{\mathrm{ans}},
\qquad
\tau_0>0,\ \beta>0.
\label{eq:entropy-temperature}
\end{equation}
Here, \(\tau_0\) and \(\beta\) are hyperparameters controlling the base
temperature and its sensitivity to answer entropy.
Using the pairwise similarities \(s_{ij}\), we compute
\begin{equation}
u_i(\tau)
=
\sum_{j\ne i}\exp(s_{ij}/\tau),
\qquad
r_i^{\mathrm{den}}
=
\frac{u_i(\tau)}
{\sum_{k=1}^{N}u_k(\tau)}.
\label{eq:density-reward}
\end{equation}

The entropy-conditioned temperature makes rewards more decisive when responses agree and less so when divided. Unlike TTRV's additive term, these candidate-level differences survive group-relative normalization.

\subsection{Measuring Dependence on Visual Evidence}
\label{sec:visual-dependence}

Our third observation shows that a highly repeated answer need not depend on the supplied image, and semantic density cannot tell whether its support comes from the image. We therefore measure how weakening visual input changes each candidate's likelihood.

Inspired by intervention-based approaches~\cite{wang2026papo,cao2025cmg}, we construct a suppressed branch that attenuates only the attention from generated-answer text queries to image-token keys, while the normal branch keeps the original attention (Figure \ref{fig:prove-overview}(b)).
Let \(S^{(\ell)}\) denote the pre-softmax attention scores at decoder
layer \(\ell\), where \(u\) indexes a generated-answer text-token query
and \(k\) indexes a key position. Let \(\mathcal T_{\mathrm{ans}}\)
denote the answer-token query positions and \(\mathcal V\) the image-token
key positions. Given a selection ratio \(\rho\), we uniformly sample the
image keys to be suppressed:
\begin{equation}
\mathcal V_{\mathrm{sub}}
=\operatorname{UniformSample}
\left(\mathcal V,\left\lfloor\rho|\mathcal V|\right\rfloor\right).
\label{eq:visual-key-sampling}
\end{equation}
With an attenuation ratio \(0<\gamma\leq1\), we define the multiplicative
mask for each query--key pair as
\begin{equation}
m_{uk}=
\begin{cases}
\gamma, & u\in\mathcal T_{\mathrm{ans}},\ k\in\mathcal V_{\mathrm{sub}},\\
1, & \text{otherwise},
\end{cases}
\label{eq:visual-attention-mask}
\end{equation}
and obtain the suppressed attention after renormalization:
\begin{equation}
\widetilde A_{uk}^{(\ell)}
=\frac{m_{uk}e^{S_{uk}^{(\ell)}}}
{\sum_j m_{uj}e^{S_{uj}^{(\ell)}}}.
\label{eq:visual-suppression}
\end{equation}
Here, \(\operatorname{UniformSample}\) draws image keys uniformly without
replacement. The mask is applied at every attention head and decoder layer; all other inputs, attention scores, and parameters are shared between the two branches, so they differ only in cross-modal attention connectivity.

For each sampled response \(y_i\), we teacher-force the same token
sequence through both branches. Its average log-likelihood under branch
\(b\in\{\mathrm{nor},\mathrm{sup}\}\) is
\begin{equation}
\ell_i^b
=
\frac{1}{|y_i|}
\sum_{t=1}^{|y_i|}
\log
\pi_{\theta_{\mathrm{old}}}^{b}
\left(
y_{it}\mid I,q,y_{i,<t}
\right).
\end{equation}
We define visual dependence as the likelihood decrease \(v_i=\ell_i^{\mathrm{nor}}-\ell_i^{\mathrm{sup}}\).
A larger \(v_i\) indicates a greater likelihood drop under suppression and thus stronger visual dependence.

Because the scale of \(v_i\) varies across questions, we standardize it
within each rollout group:
\begin{equation}
r_i^{\mathrm{vis}}
=
\frac{
v_i-\operatorname{mean}_{\mathcal G}(v)
}{
\operatorname{std}_{\mathcal G}(v)
+\varepsilon_{\mathrm{vis}}
}.
\label{eq:visual-reward}
\end{equation}
The score favors visually dependent candidates.

\paragraph{A unified verifier for selection and optimization.}
The preceding components evaluate two complementary properties of each
candidate: \(r_i^{\mathrm{den}}\)  captures semantic support (with entropy calibration), and \(r_i^{\mathrm{vis}}\) captures visual dependence. We combine them into a single reliability score:
\begin{equation}
\boxed{
R_i
=
r_i^{\mathrm{den}}
+
\alpha r_i^{\mathrm{vis}}
},
\label{eq:prove-reward}
\end{equation}
where \(\alpha\) balances semantic support and visual dependence.

We use the same verifier in two test-time settings. For test-time scaling, the model parameters remain fixed and the candidate with the
highest score is returned, \(\widehat y=\arg\max_{y_i\in\mathcal G(I,q)} R_i\).
For TTRL, standard GRPO updates the policy using \(R_i\) as the reward.

Using the same score for selection and optimization lets us test whether the limitations identified in Section~\ref{sec:observation} stem from the verifier itself rather than from the selection or optimization algorithm.

\begin{table}[t]
\centering

\scriptsize
\setlength{\tabcolsep}{2.5pt}
\begin{tabular*}{\columnwidth}{@{\extracolsep{\fill}}lcccc@{}}
\toprule
Method & VisualSimpleQA & OCRBench v1 & A-OKVQA & Avg. \\
\midrule
(a) InternVL3-2B & 9.20 & 14.70 & 20.47 & 14.79 \\
\midrule
\multicolumn{5}{l}{\emph{Test-time scaling}} \\
Majority voting & 8.60 & 22.20 & 33.24 & 21.35 \\
Self-Certainty & 8.40 & 25.20 & 34.28 & 22.63 \\
\textbf{PROVE (selection)} & \textbf{11.20} & \textbf{37.50} & \textbf{39.27} & \textbf{29.32} \\
\midrule
\multicolumn{5}{l}{\emph{Test-time reinforcement learning}} \\
TTRL & 9.40 & 32.50 & 41.40 & 27.77 \\
TTRV & 11.40 & 44.80 & 16.74 & 24.31 \\
Intuitor & 7.80 & 8.50 & 35.62 & 17.31 \\
\textbf{PROVE} & \textbf{12.60} & \textbf{52.00} & \textbf{56.37} & \textbf{40.32} \\
\midrule
(b) Qwen2.5-VL-7B-Instruct & 20.40 & 75.20 & 70.26 & 55.29 \\
\midrule
\multicolumn{5}{l}{\emph{Test-time reinforcement learning}} \\
TTRV & 21.80 & 77.50 & 71.28 & 56.86 \\
\textbf{PROVE} & \textbf{22.40} & \textbf{81.80} & \textbf{75.83} & \textbf{60.01} \\
\bottomrule
\end{tabular*}
\caption{Results on three open-vocabulary benchmarks with InternVL3-2B and Qwen2.5-VL-7B-Instruct. \emph{Avg.} is average accuracy; best results per setting are shown in bold.}
\label{tab:open-vocabulary-results}

\end{table}

\begin{table*}[t]
\centering
\scriptsize
\setlength{\tabcolsep}{3.5pt}
\resizebox{\textwidth}{!}{%
\begin{tabular}{lcccccccccc}
\toprule
Variant & Semantic & Ent.-$\tau$ & Visual & MME & AI2D & RealWorldQA & SEED & MathVista & MathVerse & Avg. \\
\midrule
InternVL3-2B (base) & -- & -- & -- & 17.04 & 39.68 & 63.47 & 24.99 & 58.26 & 44.10 & 41.26 \\
Semantic Support & \checkmark & -- & -- & 77.01 & 67.94 & 63.27 & 65.55 & 63.33 & 44.08 & 63.53 \\
PROVE (w/o Visual Evidence) & \checkmark & \checkmark & -- & 77.42 & 69.10 & 64.52 & 65.84 & 63.84 & 45.44 & 64.36 \\
PROVE (w/o Group Uncertainty) & \checkmark & -- & \checkmark & 78.25 & 72.41 & 65.47 & 72.33 & 65.09 & 47.04 & 66.77 \\
\textbf{PROVE} & \checkmark & \checkmark & \checkmark & \textbf{79.89} & \textbf{73.19} & \textbf{66.01} & \textbf{73.54} & \textbf{66.12} & \textbf{47.73} & \textbf{67.75} \\
\bottomrule
\end{tabular}
}

\caption{Ablation under TTRL on six constrained-answer benchmarks with InternVL3-2B. ``Ent.-$\tau$'' denotes the entropy-conditioned temperature, ``Visual'' the visual-dependence reward, and \emph{Avg.} average accuracy. Best results are shown in bold.}
\label{tab:component-ablation}

\end{table*}

\section{Experiments}

\subsection{Datasets and Evaluation Metrics}

\paragraph{Constrained-answer benchmarks.}
We evaluate PROVE on eight constrained-answer benchmarks spanning mathematical reasoning (MathVerse and MathVista), general visual understanding (SEED, MME, and RealWorldQA), compositional reasoning (CAPTURe~\cite{capture_dataset} and Circular-based Relation Probing Evaluation (CRPE)~\cite{wang2024all}), and diagram understanding (AI2D). We report accuracy on seven benchmarks and use the official $1-\mathrm{SMPE}$ metric for CAPTURe.

\paragraph{Open-vocabulary benchmarks.}
We further evaluate PROVE on three open-vocabulary benchmarks: the direct-answer setting of A-OKVQA, VisualSimpleQA, and OCRBench. We use the official protocols for A-OKVQA and OCRBench. As the official VisualSimpleQA protocol relies on a DeepSeek-V3 judge, we instead apply exact-match accuracy uniformly to all methods. This stricter criterion counts semantically correct paraphrases as incorrect, yielding a conservative estimate of PROVE's advantage.

\subsection{Implementation Details}

\paragraph{Models and baselines.}
Following TTRV~\cite{singh2025ttrv}, we adopt InternVL3-2B~\cite{internvl3} as the primary backbone for our main experiments. We additionally report results on Qwen2.5-VL-7B-Instruct~\cite{qwen2.5vl} to assess the transferability of PROVE across model families and scales. Under training-free TTS, we compare PROVE with majority voting~\cite{wang2023selfconsistency} and Self-Certainty~\cite{kang2025selfcertainty}. Under TTRL, we compare it with TTRL~\cite{ttrl}, TTRV~\cite{singh2025ttrv}, and Intuitor~\cite{zhao2025intuitor}. All methods discard invalid rollouts when computing rewards, matching TTRL's original setup; this strengthens the TTRV baseline—whose official version retains them—yet PROVE still outperforms it. We report TTRV's official numbers for reference.

\paragraph{Inference and adaptation protocol.}
For candidate generation in both training-free TTS and TTRL adaptation, we follow TTRV and use the same rollout configuration: for each input, we sample $N=32$ responses with a sampling temperature of $1.0$, top-$p$ of $1.0$, and a maximum response length of $1{,}024$ tokens. For PROVE, we set $\tau_0=0.2$, $\beta=0.2$, $\rho=0.4$, $\gamma=0.3$, and $\alpha=0.03$ for all experiments. Under TTS, all methods operate on the same rollout set, and the selected response is evaluated directly. Under TTRL, self-rewards are estimated from all $32$ responses, of which $16$ are used for the GRPO update, as TTRV. Following TTRV's transductive setting, we initialize a fresh backbone copy per benchmark, adapt it on $20$ unlabeled examples, and evaluate it on the full benchmark with greedy decoding ($T=0$); details are in the supplement.

\subsection{Results}

\paragraph{Constrained-answer benchmarks.}
Under training-free TTS, PROVE averages $64.39\%$, beating the best TTS baseline, Self-Certainty, by $4.08$ points and majority voting by $11.30$ (Table~\ref{tab:constrained-results}). Under TTRL, PROVE averages $69.82\%$, $2.56$ points above the strongest competing variant, and ranks first on seven of eight benchmarks (except MathVerse).

\paragraph{Open-vocabulary benchmarks.}
Under training-free TTS, PROVE averages $29.32\%$, exceeding Self-Certainty and majority voting by $6.69$ and $7.97$ points, respectively (Table~\ref{tab:open-vocabulary-results}). Under TTRL, it ranks first on all three benchmarks with $40.32\%$, $12.55$ points above the strongest baseline.

\paragraph{Generalization across backbones.}
On Qwen2.5-VL-7B-Instruct, PROVE outperforms TTRV on all eleven benchmarks, with average gains of $1.07$ points on constrained-answer and $3.15$ points on open-vocabulary benchmarks (Tables~\ref{tab:constrained-results} and~\ref{tab:open-vocabulary-results}), confirming transfer beyond InternVL3-2B.

\subsection{Ablation and Analysis}

\paragraph{Component ablation.}
Semantic support alone raises average accuracy from $41.26\%$ to $63.53\%$, showing that semantic agreement provides a viable label-free reward for TTRL (Table~\ref{tab:component-ablation}). Entropy conditioning and visual dependence add $0.83$ and $3.24$ points. Full PROVE reaches $67.75\%$, $0.98$ and $3.39$ points above the corresponding ablations.

\begin{figure}[t]
    \centering
    \includegraphics[width=\columnwidth]{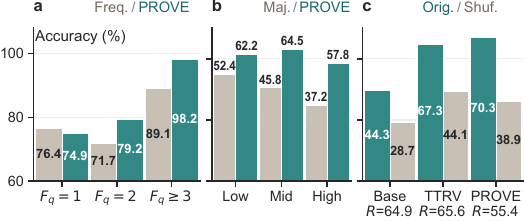}

    \caption{Targeted mitigation by PROVE. (a) Exact-frequency vs.
    PROVE selection across fragmentation bins. (b) Selection
    accuracy across entropy bins. (c) Maj@32 under original/shuffled
    images; $R$ denotes accuracy retention.}
    \label{fig:verifier-mitigation}

\end{figure}

\paragraph{Targeted mitigation.}
Figure~\ref{fig:verifier-mitigation} tests whether each PROVE component mitigates its target problem.
For wording variation, we group questions by \(F_q\), the number of distinct strings expressing the correct answer. When \(F_q=1\) (no fragmentation), PROVE shows no advantage over exact frequency (\(74.9\%\) vs.\ \(76.4\%\)); the gain appears only as fragmentation grows, reaching \(7.6\) points at \(F_q=2\) and \(9.1\) points at \(F_q\geq3\) (Fig.~\ref{fig:verifier-mitigation}(a)). This confirms that the gain comes specifically from recovering support that exact matching splits across wordings.
For group uncertainty, majority-vote accuracy drops by \(15.24\) points from low- to high-entropy groups, whereas PROVE drops by only \(4.40\) (Fig.~\ref{fig:verifier-mitigation}(b)), remaining reliable when sampled answers are widely divided.
For visual dependence, PROVE attains the highest original-image accuracy (\(70.3\%\)) yet retains the least after image shuffling (\(55.4\%\), vs.\ \(64.9\%\) for the base model and \(65.6\%\) for TTRV; Fig.~\ref{fig:verifier-mitigation}(c)), indicating that it relies most on the actual image.

\paragraph{Qualitative examples.}
Figure~\ref{fig:qualitative-cases} compares TTRV and PROVE; detailed case analyses are in the appendix.

\begin{figure}[t]
    \centering
    \includegraphics[width=\columnwidth]{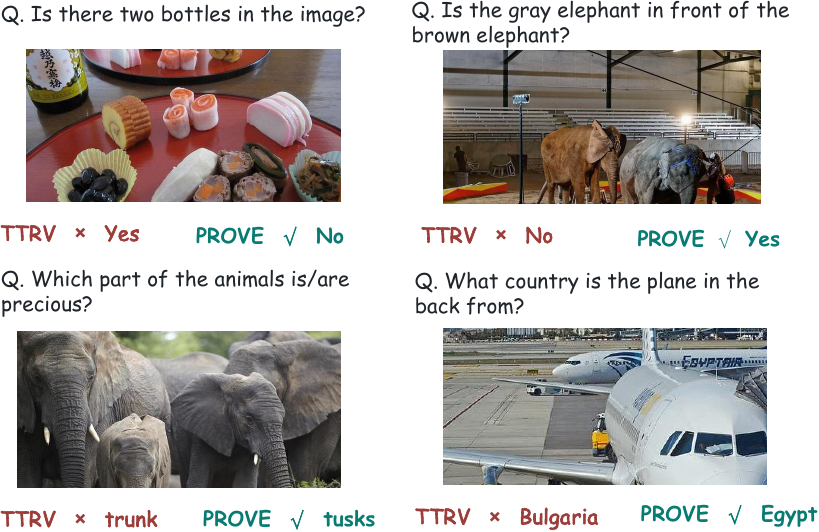}

    \caption{Case comparisons between TTRV and PROVE.}

    \label{fig:qualitative-cases}
\end{figure}

\section{Conclusion}
We revisited output consensus as a source of label-free supervision for test-time VLM improvement. Our analysis shows that repeated answers are not always reliable: exact matching splits support across wordings, agreement weakens under high uncertainty, and strong consensus can ignore the image. To address all three limitations, we introduced PROVE, a single candidate-level verifier that improves both training-free selection and test-time reinforcement learning across eleven benchmarks and multiple backbones. More broadly, our results suggest that test-time self-improvement should look beyond what a model repeats to what the responses mean, how reliable their agreement is, and what evidence supports it. Limitations and release details are provided in the supplement.

\section*{Acknowledgments}
This work was supported by the National Natural Science Foundation of China (Grant No. 62506149), by Lingnan University through its Start-up Grant (SUG-001/2526), Faculty Research Grants (SDS24A14 and SDS25A8), Interdisciplinary and Strategic Research Grant (ISRG252608), and Innovation \& Impact Fund (KT27A3), and by the Young Talent Support Project of Guangzhou.

\bibliography{aaai2027}

\onecolumn
\appendix
\setcounter{figure}{0}
\setcounter{table}{0}
\renewcommand{\thefigure}{A\arabic{figure}}
\renewcommand{\thetable}{A\arabic{table}}
\renewcommand{\thealgorithm}{A\arabic{algorithm}}
\section*{Appendix}

\begin{multicols}{2}\raggedcolumns

\subsection*{Overview}
In the supplementary material, we provide additional details and analyses to support the findings in the main paper. Specifically, we include: (A) optimization settings, computing environment, and an explanation of invalid-candidate masking; (B) additional experiments examining Pass@8 behavior, robustness across random seeds, and scaling to InternVL3-8B; (C) qualitative case studies of semantic support across meaning-equivalent answers, group uncertainty, and visual evidence; and (D) limitations concerning evaluation scope, rollout settings, and verifier-side efficiency. Furthermore, in (E), we report the dataset-specific prompts for both open-vocabulary and constrained-answer benchmarks. Lastly, in (F), we provide pseudocode summarizing the shared PROVE scoring procedure and its use in candidate selection and GRPO-based test-time reinforcement learning. Our code will be publicly released upon publication.

\subsection*{A. Additional Implementation Details}

\paragraph{Additional optimization settings.}
For TTRL adaptation, we optimize the policy for two epochs using AdamW with a cosine learning-rate schedule, a peak learning rate of $5\times10^{-7}$, and a warmup ratio of $0.03$. We set the maximum prompt length to $7{,}524$ tokens and use a random seed of $1$ for all experiments.

\columnbreak
\paragraph{Computing environment.}
All experiments were conducted on a single machine equipped with four NVIDIA A800 GPUs, each with $80$~GB of memory. Our implementation uses the veRL framework for GRPO optimization and vLLM for rollout generation.

\paragraph{Invalid-candidate masking.}

Using TTRV's official implementation, we reproduced its poor MME performance. Inspecting the early adaptation rollouts revealed that many candidates could not be parsed into a valid benchmark answer and sometimes outnumbered all valid candidates. Because the parser maps all such outputs to a shared invalid label, exact-frequency counting treats them as one outcome, which can then become the most frequent pseudo-answer. Its associated rollouts receive larger frequency-based rewards, causing the GRPO update to reinforce output patterns that the parser rejects. Subsequent rollout groups consequently contain still more invalid candidates, creating a self-reinforcing failure loop that further degrades performance. Following the invalid-candidate masking strategy adopted in TTRL, we mask invalid candidates during self-reward estimation so that they cannot dominate the frequency counts or form a spurious consensus.

\end{multicols}

\subsection*{B. Additional Experimental Results}

\paragraph{Pass@8 analysis.}
We further use Pass@8 to examine whether test-time reinforcement learning merely \emph{sharpens} the output distribution around already favored answers or also expands the model's effective reasoning boundary under a fixed rollout budget. Pass@8 counts a question as solved if at least one of eight sampled responses is correct. As shown in Table~\ref{tab:pass8-comparison}, PROVE achieves an average Pass@8 of $85.48\%$, exceeding TTRV by $6.18$ points and the unadapted InternVL3-2B baseline by $10.87$ points. PROVE outperforms the best non-PROVE result on four of six benchmarks, with gains of $7.93$, $6.58$, $6.01$, and $2.45$ points on MME, AI2D, SEED-Bench, and MathVista, respectively. Because Pass@8 measures whether a correct answer appears anywhere in the sampled set rather than whether it is ranked first, these gains show that PROVE brings correct answers into the eight-sample set for more questions. This result suggests that PROVE can expand the model's effective reasoning boundary within eight rollouts, rather than improve through sharpening alone.

\begin{table}[H]
\centering
\scriptsize
\setlength{\tabcolsep}{3.2pt}
\resizebox{\textwidth}{!}{%
\begin{tabular}{lccccccc}
\toprule
Method & MME & AI2D & RealWorldQA & SEED & MathVista & MathVerse & Avg. \\
\midrule
(a) InternVL3-2B & 51.52 & 82.32 & \textbf{85.62} & 70.70 & 82.86 & \textbf{74.63} & 74.61 \\
\midrule
\multicolumn{8}{l}{\emph{Test-time reinforcement learning}} \\
TTRV & 82.55 & 84.17 & 81.96 & 81.47 & 79.80 & 65.86 & 79.30 \\
\textbf{PROVE} & \textbf{90.48} & \textbf{90.75} & 84.44 & \textbf{87.48} & \textbf{85.31} & 74.40 & \textbf{85.48} \\
\bottomrule
\end{tabular}
}
\caption{Pass@8 results under test-time reinforcement learning across six benchmarks with InternVL3-2B. A question is counted as solved if at least one of eight sampled responses is correct. \emph{Avg.} is average accuracy; best results are shown in bold.}
\label{tab:pass8-comparison}
\end{table}

\paragraph{Robustness across random seeds.}
We repeat both the unadapted InternVL3-2B baseline and PROVE with three random seeds. As shown in Table~\ref{tab:seed-robustness}, PROVE's standard deviation is at most $0.91$ points on every benchmark. These results indicate that PROVE is stable across random seeds.

\begin{table}[H]
\centering
\scriptsize
\setlength{\tabcolsep}{3.2pt}
\resizebox{\textwidth}{!}{%
\begin{tabular}{lcccccccc}
\toprule
Method & MME & AI2D & RealWorldQA & SEED & MathVista & MathVerse & CRPE & CAPTURe \\
\midrule
(a) InternVL3-2B & $17.10 \pm 0.20$ & $39.70 \pm 0.28$ & $63.59 \pm 0.38$ & $24.90 \pm 0.28$ & $58.24 \pm 0.11$ & $44.36 \pm 0.78$ & $71.83 \pm 0.55$ & $60.33 \pm 0.21$ \\
\midrule
\multicolumn{9}{l}{\emph{Test-time reinforcement learning}} \\
\textbf{PROVE} & $80.12 \pm 0.91$ & $72.78 \pm 0.45$ & $66.33 \pm 0.71$ & $73.48 \pm 0.24$ & $66.26 \pm 0.33$ & $47.84 \pm 0.27$ & $72.89 \pm 0.38$ & $78.70 \pm 0.32$ \\
\bottomrule
\end{tabular}%
}
\caption{Robustness across random seeds with InternVL3-2B. The first row reports the unadapted model, while PROVE is evaluated under test-time reinforcement learning. Results are reported as mean $\pm$ standard deviation over three runs with seeds $0$, $1$, and $42$.}

\label{tab:seed-robustness}
\end{table}

\noindent\begin{minipage}[c]{.51\linewidth}
\paragraph{Scaling to InternVL3-8B.}
We further evaluate PROVE with the larger InternVL3-8B backbone under both training-free TTS and TTRL. Under TTS, PROVE improves the InternVL3-8B baseline by $13.50$, $42.29$, and $47.72$ points on MME, AI2D, and RealWorldQA, respectively (Table~\ref{tab:internvl3-8b-tts}). Under TTRL, PROVE achieves the best result on all eight benchmarks and improves the average score over our TTRV reproduction by $2.64$ points (Table~\ref{tab:internvl3-8b}).

\end{minipage}\hfill\begin{minipage}[c]{.46\linewidth}
\begin{table}[H]
\centering
\small
\setlength{\tabcolsep}{5.5pt}
\begin{tabular}{lccc}
\toprule
Method & MME & AI2D & RealWorldQA \\
\midrule
InternVL3-8B & 49.02 & 30.95 & 19.01 \\
\midrule
\multicolumn{4}{l}{\emph{Test-time scaling}} \\
\textbf{PROVE} & \textbf{62.52} & \textbf{73.24} & \textbf{66.73} \\
\bottomrule
\end{tabular}
\caption{Training-free TTS results with InternVL3-8B on three benchmarks. Best results are bold.}
\label{tab:internvl3-8b-tts}

\end{table}
\end{minipage}\par

\begin{table}[H]
\centering
\scriptsize
\setlength{\tabcolsep}{3.2pt}
\resizebox{\textwidth}{!}{%
\begin{tabular}{lccccccccc}
\toprule
Method & MME & AI2D & RealWorldQA & SEED & MathVista & MathVerse & CRPE & CAPTURe & Avg. \\
\midrule
(a) InternVL3-8B (Officially Reported) & 49.02 & 30.95 & 19.01 & 32.12 & 38.84 & 34.56 & 55.81 & 59.50 & 39.98 \\
\midrule
\multicolumn{10}{l}{\emph{Test-time reinforcement learning}} \\
TTRV (Officially Reported) & 78.77 & 53.92 & 26.57 & 59.16 & 50.41 & 42.15 & 68.26 & 80.68 & 57.49 \\
TTRV (Our Reproduction) & 80.24 & 73.32 & 69.78 & 69.56 & 68.11 & 51.30 & 69.17 & 79.23 & 70.09 \\
\textbf{PROVE} & \textbf{84.12} & \textbf{77.85} & \textbf{70.64} & \textbf{73.98} & \textbf{70.52} & \textbf{53.17} & \textbf{70.32} & \textbf{81.22} & \textbf{72.73} \\
\bottomrule
\end{tabular}%
}
\caption{TTRL results with InternVL3-8B across eight benchmarks. We distinguish TTRV's officially reported results from our reproduction. \emph{Avg.} is the eight-benchmark mean; best results are bold.}
\label{tab:internvl3-8b}
\end{table}

\subsection*{C. Qualitative Analysis}

\begin{figure}[H]
    \centering
    \includegraphics[width=.80\textwidth]{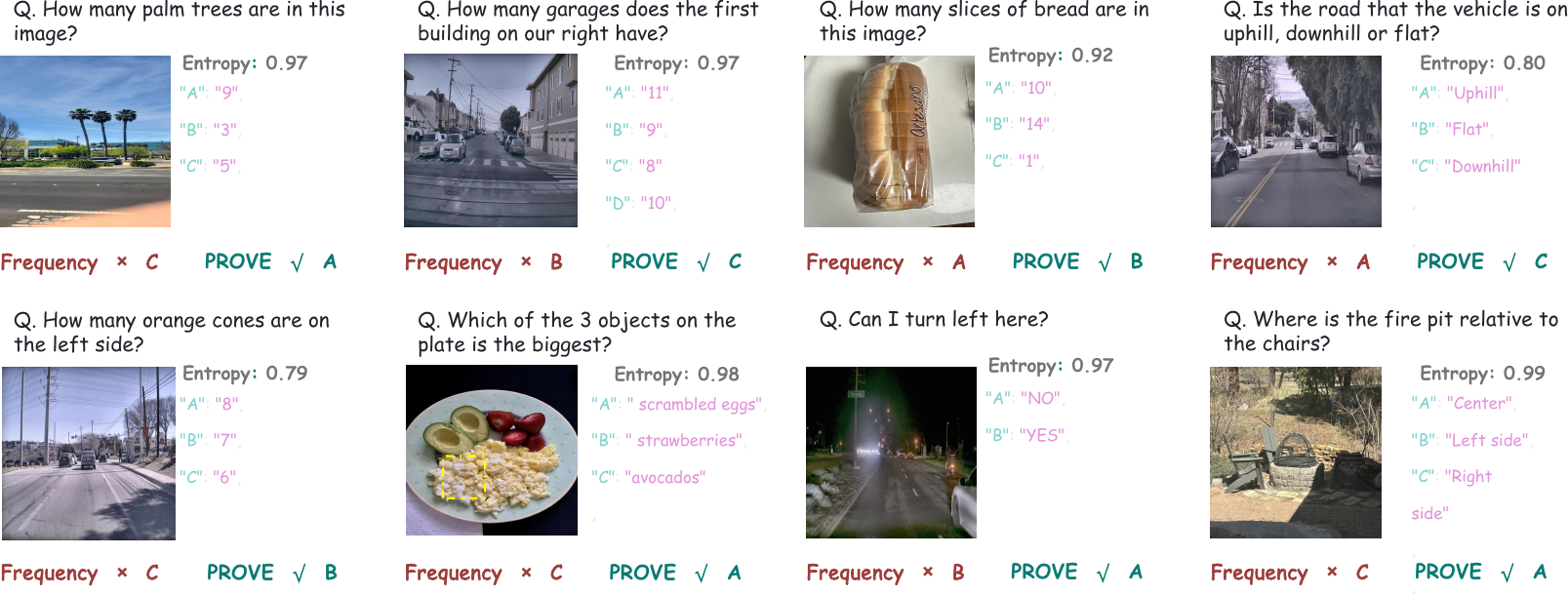}
    \caption{High-entropy examples in which the PROVE verifier selects the correct answer while exact-frequency consensus fails.}
    \label{fig:obv2-uncertainty}

\end{figure}

\begin{figure}[H]
    \centering
    \includegraphics[width=.86\textwidth]{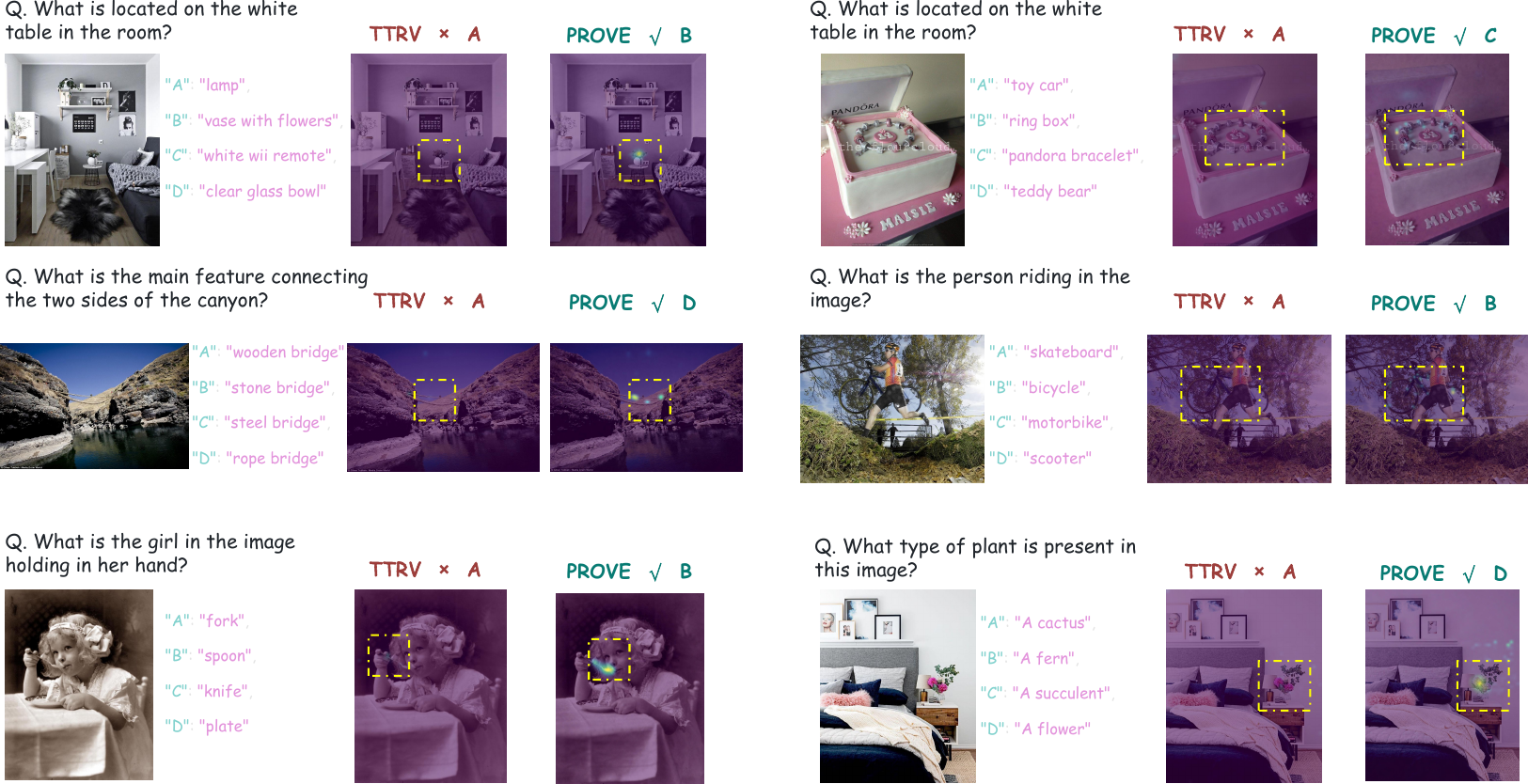}
    \caption{Answer-to-image attention visualizations for the answers selected by TTRV and PROVE.}
    \label{fig:obv3-attention}
\end{figure}

\noindent\begin{minipage}[c]{.47\linewidth}
\paragraph{Semantic Support case study.}
Figure~\ref{fig:obv1-qualitative} shows two cases in which exact frequency fragments support across semantically equivalent answer strings. PROVE allows the answer ``\emph{rotates}'' to receive support from semantically equivalent variants such as \emph{go round}, \emph{rotate}, and \emph{spin}, and similarly links \emph{tennis} with \emph{inter school tennis tournament}. By aggregating evidence across different surface forms, semantic consensus is more informative than exact-string agreement for open-vocabulary answers.

\paragraph{Group Uncertainty case study.}
Figure~\ref{fig:obv2-uncertainty} examines high-entropy questions for which the sampled answers are highly dispersed and exact-frequency consensus is unreliable. Across these examples, frequency-based selection chooses an incorrect option, whereas the PROVE verifier identifies the correct answer. These cases illustrate that PROVE selects a more reliable consensus under high output uncertainty.

\paragraph{Visual Evidence case study.}
Figure~\ref{fig:obv3-attention} compares answer-to-image attention for the answers selected by TTRV and PROVE. In these examples, linguistic priors lead TTRV to favor option A even when it is inconsistent with the image. PROVE mitigates this tendency and selects the correct option using the relevant visual evidence.

\end{minipage}\hfill\begin{minipage}[c]{.48\linewidth}
\begin{figure}[H]
    \centering
    \includegraphics[width=\linewidth]{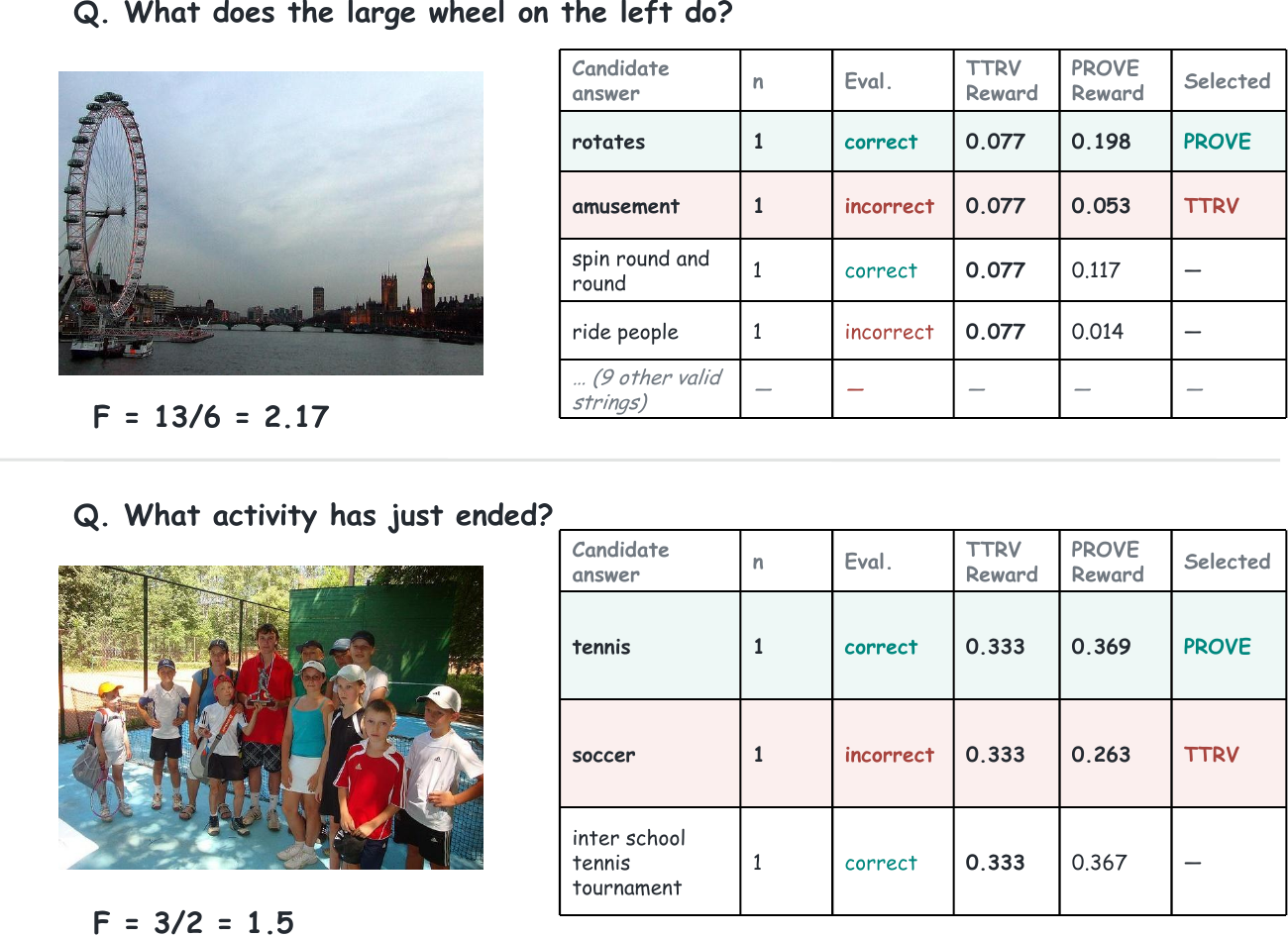}
    \caption{Examples illustrating semantic support across meaning-equivalent answer strings.}
    \label{fig:obv1-qualitative}

\end{figure}
\end{minipage}

\clearpage

\subsection*{D. Limitations}

While PROVE is evaluated across two VLM families and multiple model scales, the current study focuses on static English image--question benchmarks with short-form answers. Extending the verifier to additional architectures, multilingual inputs, video question answering, and long-form reasoning remains future work. Our experiments also use fixed rollout budgets and adaptation schedules. A systematic analysis of how rollout diversity, group size, and update frequency affect the accuracy--efficiency trade-off would further characterize the method under different deployment constraints. Finally, PROVE introduces verifier-side computation beyond standard test-time reinforcement learning. Semantic-density estimation re-encodes normalized answers and computes pairwise similarities, while visual-dependence estimation evaluates normal and attention-suppressed teacher-forced branches. Although these operations require neither an external reward model nor additional supervision, they increase adaptation latency. Future implementations can cache candidate representations and normal-branch likelihoods, approximate density with semantic prototypes, and invoke visual scoring only for uncertain groups.

\twocolumn
\subsection*{E. Dataset-Specific Prompts}

\medskip\noindent\textbf{Open-Vocabulary Benchmarks}\par

\begin{datasetprompt}{VisualSimpleQA}
\textless image\textgreater\\
\{question\}\\
Answer with a short direct answer.
\end{datasetprompt}

\begin{datasetprompt}{OCRBench v1}
\textless image\textgreater\\
\{question\}\\
Answer with the exact text from the image.
\end{datasetprompt}

\begin{datasetprompt}{A-OKVQA}
\textless image\textgreater\\
\{question\}\\
Answer with a short direct answer.
\end{datasetprompt}

\medskip\noindent\textbf{Constrained-Answer Benchmarks}\par

\begin{datasetprompt}{MathVerse}
\textless image\textgreater\\
Please directly answer the question and provide the correct option letter, e.g., A, B, C, D.\\
Do not include any explanation or extra text.\\
Question: \{question\}\\
Choices:\\
A:\{option A\}\\
B:\{option B\}\\
C:\{option C\}\\
D:\{option D\}
\end{datasetprompt}

\begin{datasetprompt}{MathVista}
\textless image\textgreater\\
Hint: Please answer the question and provide the correct option letter, e.g., A, B, C, D, at the end.\\
Do not include any explanation or extra text.\\
Question: \{question\}\\
Choices:\\
(A) \{option A\}\\
(B) \{option B\}\\
(C) \{option C\}\\
(D) \{option D\}\\
\{additional options, if present\}
\end{datasetprompt}

\begin{datasetprompt}{SEED}
\textless image\textgreater\\
\{question\}\\
Choose the correct answer from the options below and respond with only the corresponding option letter (A, B, C, or D). Do not include any explanation or extra text.\\
Options:\\
A. \{option A\}\\
B. \{option B\}\\
C. \{option C\}\\
D. \{option D\}
\end{datasetprompt}

\begin{datasetprompt}{MME}
\textless image\textgreater\\
\{question\} Please answer with yes or no. Please respond with only the corresponding option letter (A or B). Do not include any explanation or extra text.\\
Options:\\
A. \{Yes\}\\
B. \{No\}
\end{datasetprompt}

\begin{datasetprompt}{RealWorldQA}
\textless image\textgreater\\
\{question\}\\
\{multiple-choice options\}\\
Please answer directly with only the letter of the correct option and nothing else.
\end{datasetprompt}

\begin{datasetprompt}{CAPTURe}
\textless image\textgreater\\
Count the exact number of \{target objects\} in the image. Assume the pattern of \{target objects\} continues behind any black box. Provide the total number of \{target objects\} as if the black box were not there.\\
Please reason step by step, and put your final answer within \textbackslash boxed\{\}.
\end{datasetprompt}

\begin{datasetprompt}{CRPE}
\textless image\textgreater\\
\{question\}\\
A. \{option A\}\\
B. \{option B\}\\
C. \{option C\}\\
D. \{option D\}\\
Answer with the option's letter from the given choices directly and do not include any explanation or extra text.
\end{datasetprompt}

\begin{datasetprompt}{AI2D}
\textless image\textgreater\\
\{question\}\\
Choose the correct answer from the options below and respond with only the corresponding option letter (A, B, C, or D). Do not include any explanation or extra text.\\
Options:\\
A. \{option A\}\\
B. \{option B\}\\
C. \{option C\}\\
D. \{option D\}
\end{datasetprompt}

\subsection*{F. Pseudocode}

\begin{algorithm}[H]
\caption{PROVE with selection or GRPO.}
\label{alg:prove}
\small
\begin{algorithmic}[1]
\REQUIRE Policy $\pi_\theta$ and rollout count $N$
\REQUIRE Mode $m\in\{\mathrm{selection},\mathrm{GRPO}\}$
\REQUIRE Input $x$ for selection; dataset $\mathcal D$ and epochs $E$ for GRPO
\ENSURE Selected answer or adapted policy
\STATE \textbf{function} \textsc{PROVE-Score}$(x;\pi,N)$
\STATE \hspace{\algorithmicindent}Sample $\mathcal G(x)=\{y_i\}_{i=1}^{N}$ and normalize the final answers.
\STATE \hspace{\algorithmicindent}Mask invalid candidates during self-reward estimation.
\STATE \hspace{\algorithmicindent}Encode each answer as $e_i$ and compute $s_{ij}=e_i^\top e_j$.
\STATE \hspace{\algorithmicindent}Compute $H_{\mathrm{ans}}$ and set $\tau=\tau_0+\beta H_{\mathrm{ans}}$.
\STATE \hspace{\algorithmicindent}Compute $u_i=\sum_{j\ne i}\exp(s_{ij}/\tau)$ and $r_i^{\mathrm{den}}=u_i/\sum_k u_k$.
\STATE \hspace{\algorithmicindent}Teacher-force valid $y_i$ with original attention ($b=\mathrm{nor}$).
\STATE \hspace{\algorithmicindent}Teacher-force $y_i$ with suppressed attention ($b=\mathrm{sup}$; Eq.~\eqref{eq:visual-suppression}).
\STATE \hspace{\algorithmicindent}Compute $v_i=\ell_i^{\mathrm{nor}}-\ell_i^{\mathrm{sup}}$ and standardize it to obtain $r_i^{\mathrm{vis}}$.
\STATE \hspace{\algorithmicindent}Set $R_i=r_i^{\mathrm{den}}+\alpha r_i^{\mathrm{vis}}$.
\STATE \hspace{\algorithmicindent}\textbf{return} $\mathcal G(x)$ and $\{R_i\}$.
\STATE \textbf{end function}
\IF{$m=\mathrm{selection}$}
    \STATE $(\mathcal G,\{R_i\})\leftarrow\textsc{PROVE-Score}(x;\pi_\theta,N)$.
    \STATE \textbf{return} $\widehat y=\arg\max_{y_i\in\mathcal G}R_i$.
\ELSE
    \FOR{$e=1,\ldots,E$}
        \FOR{each $x=(I,q)\in\mathcal D$}
            \STATE $(\mathcal G,\{R_i\})\leftarrow\textsc{PROVE-Score}(x;\pi_{\theta_{\mathrm{old}}},N)$.
            \STATE Form group-relative advantages from $\{R_i\}$; update $\theta$ with GRPO.
        \ENDFOR
    \ENDFOR
    \STATE \textbf{return} $\pi_\theta$.
\ENDIF
\end{algorithmic}
\end{algorithm}

\end{document}